\documentclass[letterpaper]{article} % DO NOT CHANGE THIS
\usepackage[preprint]{aaai2027}  % DO NOT CHANGE THIS
\usepackage[hyphens]{url}  % DO NOT CHANGE THIS
\usepackage{graphicx} % DO NOT CHANGE THIS
\usepackage{natbib}  % DO NOT CHANGE THIS AND DO NOT ADD ANY OPTIONS TO IT
\usepackage{caption} % DO NOT CHANGE THIS AND DO NOT ADD ANY OPTIONS TO IT
\usepackage{booktabs}
\usepackage{amsmath}
\providecommand{\href}[2]{#2} % aaai2027.bst emits \href; hyperref is not allowed
\newcommand{\ci}[2]{\ensuremath{\,[#1,\,#2]}}
\title{Jev Digital Twin: Accurate, Cheap Twins of Individuals\\for Millions, via Theory of Mind Learned from Choices}
\author{
\normalfont\fontsize{10}{12}\selectfont
\makebox[0.96\textwidth][s]{\mbox{Wanghao Ye\textsuperscript{1}}\hfill \mbox{Sihan Chen\textsuperscript{2}}\hfill \mbox{Bowei Tian\textsuperscript{1}}\hfill \mbox{Yiting Wang\textsuperscript{1}}\hfill \mbox{Shwai He\textsuperscript{1}}\hfill \mbox{Guoheng Sun\textsuperscript{1}}\hfill \mbox{Ziyi Wang\textsuperscript{3}}\hfill \mbox{Ziyao Wang\textsuperscript{1}}\hfill \mbox{Yexiao He\textsuperscript{1}}}\\[1pt]
\makebox[0.96\textwidth][s]{\mbox{Zheyu Shen\textsuperscript{1}}\hfill \mbox{Meng Liu\textsuperscript{1}}\hfill \mbox{Yuning Zhang\textsuperscript{1}}\hfill \mbox{Meng Feng\textsuperscript{1}}\hfill \mbox{Yanhong Qian\textsuperscript{1}}\hfill \mbox{Siyuan Peng\textsuperscript{1}}\hfill \mbox{Yilong Dai\textsuperscript{4}}\hfill \mbox{Zhenle Duan\textsuperscript{1}}}\\[1pt]
\makebox[0.96\textwidth][s]{\mbox{Joshua Liu\textsuperscript{2}}\hfill \mbox{Lang Xiong\textsuperscript{5}}\hfill \mbox{Zhaoyi Liu\textsuperscript{1}}\hfill \mbox{Daeun Jung\textsuperscript{1}}\hfill \mbox{Aditya Sarkar\textsuperscript{1}}\hfill \mbox{Parastoo Pilevar\textsuperscript{1}}\hfill \mbox{Xiaochuan Gong\textsuperscript{1}}}\\[1pt]
\makebox[0.96\textwidth][s]{\mbox{Yancheng Zhu\textsuperscript{1}}\hfill \mbox{Yingying Fan\textsuperscript{1}}\hfill \mbox{Qiong Wang\textsuperscript{1}}\hfill \mbox{Nikhil Shah\textsuperscript{7}}\hfill \mbox{Florence Xini Doo\textsuperscript{7,8}}\hfill \mbox{Hanzhang Qin\textsuperscript{6}}\hfill \mbox{Ang Li\textsuperscript{1}}}
}
\affiliations{
\normalfont\fontsize{8.5}{10.5}\selectfont
\mbox{\textsuperscript{1}University of Maryland, College Park}\hspace{0.9em}\mbox{\textsuperscript{2}Carnegie Mellon University}\hspace{0.9em}\mbox{\textsuperscript{3}Texas A\&M University}\\[1pt]
\mbox{\textsuperscript{4}The University of Alabama}\hspace{0.9em}\mbox{\textsuperscript{5}Stanford University}\hspace{0.9em}\mbox{\textsuperscript{6}National University of Singapore}\\[1pt]
\mbox{\textsuperscript{7}University of Maryland Institute for Health Computing}\hspace{0.9em}\mbox{\textsuperscript{8}University of Maryland School of Medicine}
}

\begin{document}
\maketitle

\begin{abstract}
Market and financial researchers, policymakers and platforms need digital twins that know each person, say how sure they are and run affordably for millions. Prompted LLM twins vary too little across people and are often poorly calibrated: on held-out purchases, a released GPT-4.1 twin reaches 85\% of human retest agreement, below 86\% when ignoring the person. Bayesian observers infer preferences well but need hand-built models and per-person fitting. To make individual choice prediction accurate, calibrated and affordable at scale, we introduce Jev Digital Twin, a 4B model that learns individual theory of mind from choices with one shared adapter. A profile and past choices yield calibrated choice probabilities; new people need a few lines of text, no training. It achieves state-of-the-art individual choice prediction: on 397 held-out people it reaches 92\% of human retest agreement and tells people apart better than the Bayesian observer in a preregistered test. In development, it leads all 11 twins, including GPT-4.1, Gemini and 70B Centaur, by 5.7--32.0 normalized accuracy points (all significant) and alone beats ignoring the person. It says how sure it is: in development, its mean probabilities across people miss purchase shares by 1.2 percentage points on average, against 9.5 for the GPT-4.1 twin. And it is cheap: a third of Centaur's GPU time and, at median H100 prices, under a tenth of the GPT-4.1 twin's input-token bill.
\end{abstract}

% v18 (1 Dec 2026, Howard: Fig. 2 one plot that pulls our model away from the rest; a third figure that looks inside).
% All three body figures are one column wide: Fig. 1 simple system figure (fig/make_fig_sys_col.py); Fig. 2 accuracy
% against cost for every twin (fig/make_fig_results_v5.py); Fig. 3 logit lens (fig/make_fig_lens_col.py).
\newcommand{\FigSystem}{%
\begin{figure}[t]
\centering
\includegraphics[width=\columnwidth]{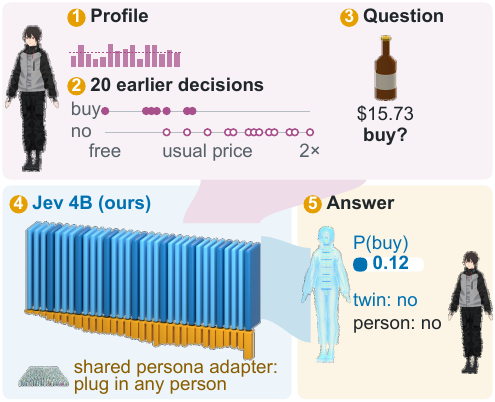}
\caption[System]{\textbf{Jev Digital Twin.} Our 4B model with one shared persona adapter turns any person's profile, 20 earlier decisions and a question into a calibrated probability.}
\label{fig:simple}
\end{figure}}
\newcommand{\FigResults}{%
\begin{figure}[t]
\centering
\includegraphics[width=\columnwidth]{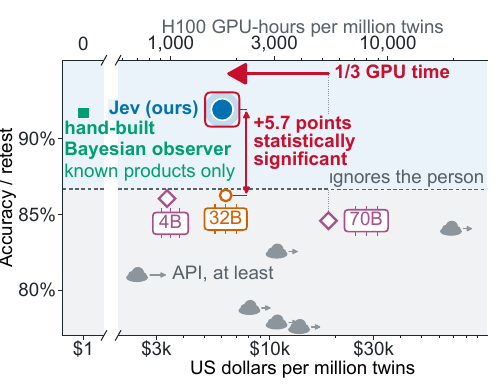}
\caption[Results]{\textbf{Jev is the only twin that beats ignoring the person, at low cost.} Development; accuracy relative to retest; cost: H100 at \$3.49/h or API input tokens. Chips: Qwentaur \citep{oh2026small}, Qwen2.5-32B \citep{qwen2025}, Centaur; clouds: GPT, Gemini; green: hand-built Bayesian observer (CPU; known products only). Red: statistically significant lead over the best other twin (95\% CI 3.3--8.2); GPU time vs.\ Centaur.}
\label{fig:results}
\end{figure}}
\newcommand{\FigHW}{%
\begin{figure}[t]
\centering
\includegraphics[width=\columnwidth]{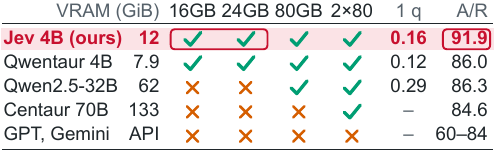}
\caption[Hardware]{\textbf{Higher accuracy within 16\,GB.} Tick: measured peak VRAM fits one GPU (or two 80\,GB). A/R: accuracy / retest (\%); 1\,q: seconds per question on one H100 (--: untimed).}
\label{fig:hw}
\end{figure}}
\newcommand{\FigLens}{%
\begin{figure}[t]
\centering
\includegraphics[width=\columnwidth]{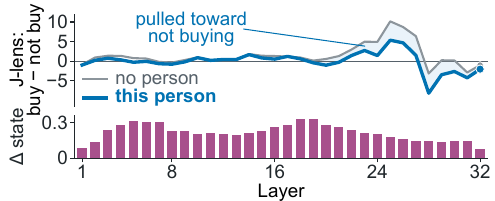}
\caption[Lens]{\textbf{Inside the twin, this person moves the answer toward what they chose.} Jacobian lens \citep{gurnee2026workspace} per layer on Fig.~\ref{fig:simple}'s question, without and with the person (P(buy) 27\% and 12\%; they did not buy); bars: state change.}
\label{fig:lens}
\end{figure}}

\FigSystem

\section{Introduction}
LLM digital twins are used to forecast demand \citep{gui2023causal}, act for people in finance \citep{dong2025finance}, simulate stock markets \citep{yang2025twinmarket}, test vaccine policies \citep{hou2025vacsim} and model platform users \citep{zhang2025usersim}. Researchers also poll synthetic populations \citep{argyle2023outofone} and rerun behavioural and economic studies \citep{aher2023turing,horton2023homo}; in dating apps, twins meet people for their owners \citep{ye2025cognipair,ye2026cognibit}. For individual decisions and population forecasts alike, a twin must know each person, say how sure it is and be cheap to run. \FigResults

Each current approach misses at least one. \textit{Prompted LLM twins} built from interviews answer surveys 85\% as accurately as people repeat their own answers two weeks later \citep{park2024agents}, but accuracy also rewards typical answers: across 19 studies, twins given each person's 500-plus answers improved only modestly over the base LLM and varied too little across people \citep{peng2025funhouse}. A twin can hold a first date like its owner yet not judge it like them \citep{ye2026twin}. These twins give hard answers or poorly calibrated probabilities, which limit population forecasts, and they are heavy (Fig.~\ref{fig:hw}). Training on human choices is not enough: in development, even 70B Centaur \citep{binz2025centaur} does no better than ignoring the person. \textit{Bayesian observers}, structured models from cognitive science, infer preferences from choices, as children \citep{lucas2014child} and adults predicting a partner \citep{barnby2022knowing} do, but need hand-built models and per-person fitting.

\begin{figure}[t]
\centering
\includegraphics[width=\columnwidth]{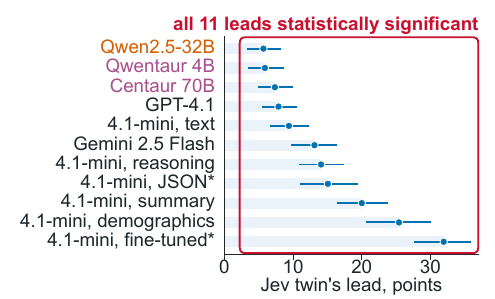}
\caption{\textbf{The Jev twin leads all 11 twins, every lead statistically significant.} Development; lead in points of accuracy relative to retest; bars: paired 95\% intervals (crossed bootstrap of people and products). *, scored on the 158 (JSON) and 244 (fine-tuned) people with released predictions, the Jev twin too.}
\label{fig:leads}
\end{figure}

Jev Digital Twin (Fig.~\ref{fig:simple}) has all three. It learns theory of mind for one person from what people choose: it reads a person's profile and 20 past choices through one shared adapter on a 4B model, so a new person costs a few lines of text, not a training run. ToM research asks for exactly this: evaluation on specific individuals rather than population consensus \citep{mo2026suite}, with traits that carry across contexts \citep{alon2026tom4ai}. ToMnet learned it from an artificial agent's past episodes \citep{rabinowitz2018mtom}; Jev learns it from real people's choices. Our contributions:
\begin{itemize}\setlength{\itemsep}{1pt}\setlength{\parskip}{0pt}
\item \textbf{State-of-the-art twins.} On 397 held-out people, Jev reaches 92\% of human retest agreement, against 85\% for the GPT-4.1 twin; it matches the hand-built Bayesian observer in accuracy and tells people apart better (statistically significant). In development it alone among twins beats ignoring the person and leads all 11 by 5.7 to 32.0 points (Figs.~\ref{fig:results}, \ref{fig:leads}).
\item \textbf{Accurate for the population.} In development, its calibrated probabilities miss purchase shares by 1.2 percentage points on average, against 9.5 for the GPT-4.1 twin.
\item \textbf{Light and cheap.} It fits one 16\,GB GPU, where 32B and 70B twins do not, and answers one question in 0.16 seconds, against 0.29 for the 32B twin. A million twins with 88 decisions each cost about \$6,000 of H100 time, against at least \$68,000 in GPT-4.1 input tokens.
\item \textbf{Evidence of individual ToM.} With another person's choices it loses half its gain over the profile alone; inside, this person pulls the answer toward what they chose (Fig.~\ref{fig:lens}).
\item \textbf{Beyond purchases.} In pilots trained on 13 studies, Jev tells new people apart better than released GPT-5 and Gemini 3 Pro twins (statistically significant); in 4 studies held out from training, it is level with the best single released twin.
\end{itemize}

\FigHW
\FigLens
\noindent\textbf{Model and data.} We evaluate purchases in Twin-2K-500 \citep{toubia2025twin}: 2,058 US adults answered twice whether they would buy 40 grocery products at displayed prices. The twin sees a profile and 20 earlier decisions on other products. A 4B decision model (Vev on Qwen3.5-4B; \citealt{vev2026}) scores each yes/no question in one forward pass. One shared low-rank persona adapter \citep{hu2022lora} is learned from the choices of 949 people, with distillation toward the Bayesian observer. We locked away 412 people (397 scorable) before building the model. Following \citet{park2024agents}, we normalize accuracy by human retest agreement (83.5\% held out, 84.8\% in development).

\noindent\textbf{Results.} Held out (Table~\ref{tab:acc}), Jev wins the three preregistered tests of telling people apart (Holm $p=0.006$). Unlike the observer, it needs no per-product estimates: on 8 products never used as training targets, its accuracy is unchanged. In SUITE's shuffled-history control \citep{mo2026suite}, another person's choices cost half the gain: Jev attributes preferences to this person.

\noindent\textbf{Discussion.} Jev makes calibrated twins of individuals affordable for market research, finance, policy and platforms: a billion twins would cost about \$6 million of H100 time. At 4B it also fits edge hardware \citep{shen2025edgelora}, but should run only with consent: such models can exploit people \citep{masters2026deception}. We claim preference attribution from behaviour, not the mental-state reasoning vignette tests probe \citep{kosinski2024tom,strachan2024testing,ullman2023trivial}. So far we have tested purchases in one US panel and piloted other studies; goals and beliefs \citep{shi2025mumatom}, intentions \citep{pastershainkopf2026} and mental states in dialogue \citep{shinoda2025tomato,rectom2026} come next. Code and weights will be released, so anyone who simulates people can add a person to the purchase twin with a profile and 20 past choices, no training needed.

\clearpage
\bibliography{refs}

\section{Appendix}
\textbf{The yardstick.} Accuracy is normalized by human retest agreement: $100\times\mathrm{accuracy}/\mathrm{retest}$ (Table~\ref{tab:acc}). Retest is 83.5\% held out and 84.8\% on the same 9,184 development decisions; it is a reference, not a hard ceiling. For reference, Jev's unnormalized accuracy is 76.5\% held out and 78.0\% in development. The released GPT-4.1 twin gives hard answers from different information; with no recorded choices the Bayesian observer is the population model. Accuracy rewards answers near the typical choice, which is why ignoring the person scores 86\% held out.
% v19q: one-column Table 1; accuracy / retest from unrounded frozen aggregates
\begin{table}[h]
\centering
\footnotesize
\setlength{\tabcolsep}{1.75pt}
\renewcommand{\arraystretch}{0.92}
\begin{tabular}{@{}lccccccc@{}}
\toprule
 & \multicolumn{3}{c}{Held-out, 397} & & \multicolumn{3}{c}{Development, 316} \\
\cmidrule{2-4}\cmidrule{6-8}
 & A/R\,\% & $r$ & Brier & & A/R\,\% & $r$ & Brier \\
\midrule
\textbf{Jev Digital Twin (ours)} & \textbf{91.7} & \textbf{.380} & \textbf{.158} &  & \textbf{91.9} & \textbf{.384} & \textbf{.150} \\
\quad profile only & 87.3 & .212 & .179 &  & 88.2 & .215 & .169 \\
\addlinespace[2pt]
Qwen2.5-32B, prompted$^a$ & -- & -- & -- &  & 86.3 & .279 & .180 \\
Qwentaur 4B$^a$ & -- & -- & -- &  & 86.0 & .231 & .181 \\
Centaur 70B$^a$ & -- & -- & -- &  & 84.6 & .292 & .185 \\
GPT-4.1 twin, released$^b$ & 84.5 & .051 & -- &  & 84.1 & .040 & -- \\
\addlinespace[2pt]
Bayesian observer & 91.6 & .362 & .159 &  & 91.7 & .374 & .151 \\
Population model & 86.4 & 0 & .184 &  & 86.7 & 0 & .176 \\
\addlinespace[2pt]
Own earlier answer$^c$ & 100 & .543 & -- &  & 100 & -- & -- \\
\bottomrule
\end{tabular}
\caption{\textbf{Against other twins and structured models.} Held-out: 397 sealed people, 14,503 decisions; development: 316 people, 9,184 decisions, same input for every open-weight twin. A/R: $100\times\mathrm{accuracy}/\mathrm{retest}$; retest 83.5\% held out, 84.8\% in development. $r$: between-person correlation within product--price cells; Brier: mean squared error of the probability. $^a$Open-weight model as released, with a calibration map fitted on development people (before calibration: 83.3, 82.9, 84.5\% of retest); not run on held-out people. $^b$Published hard answers from its own long persona. $^c$Retest; no model sees it.}
\label{tab:acc}
\end{table}

\textbf{Telling people apart.} The preregistered tests use the between-person correlation $r$ of predicted probability and choice within each product--price cell, averaged over products, which rewards only telling people apart (Table~\ref{tab:acc}). Jev minus observer $+0.018$\ci{0.007}{0.028}; adding 20 choices to the profile $+0.167$\ci{0.132}{0.202}; full over simpler training (3.5 times fewer updates, about half the distinct labels per person, no distillation) $+0.011$\ci{0.003}{0.019}; Holm-adjusted $p=0.006$ for each. Cut to yes or no at the GPT-4.1 twin's rate of yes answers (threshold set in development), Jev Digital Twin still reaches 0.27. In development it leads the three released open-weight models on $r$ by $+0.09$ to $+0.15$. Cues (development, all 40 products): another person's 20 choices, with the same number of purchases, lower $r$ from 0.382 to 0.295 ($+0.087$\ci{0.069}{0.106}); moving them to other products costs $0.029$\ci{0.020}{0.040}.

The three tests above were added before scoring. Of the four tests prespecified earlier, three passed; the fourth, on an earlier version's calibration, fell short of showing non-inferiority (Brier excess 0.0005, 95\% CI $-$0.002 to 0.004; margin 0.003).

\textbf{Calibration.} Held-out Brier score 0.158 with or without the calibration map (observer 0.159). The prompted 32B twin's raw probabilities score 0.272 in development, worse than the population model (0.176), and 0.180 after a fitted map; the twin's Brier is lower than each released open-weight model's by 0.031 to 0.035, every interval excluding 0.

\textbf{GPU time} (Fig.~\ref{fig:results}). On H100s, over the same 480 people, the Jev twin needed 6.2 GPU-seconds per person, Qwentaur 4B 3.5 and Centaur 70B 19.2 (two GPUs). The 32B twin fits one 80\,GB H100; there, on 24 people, it took 1.04 times the Jev twin's time (95\% CI 0.99--1.08; 6.7 and 6.4 seconds per person), so Fig.~\ref{fig:results} prices it at 6.5 GPU-seconds. Asked a single question (each person's first, with the profile and 20 earlier decisions), the Jev twin took 0.16 seconds and the 32B twin, which has no prefix to reuse, 0.29 (1.87 times as long; 95\% CI 1.77--2.02). Qwentaur 4B took 0.12 seconds (0.76 times the Jev twin's; 95\% CI 0.69--0.86): it reads the profile once, where the Jev twin's base model writes it twice (about 1,600 against 3,300 tokens). Released twins run through APIs whose GPU time is not disclosed.

\textbf{Cost} (Fig.~\ref{fig:results}). Inference only, a million twins with 88 decisions each. Local models: the H100 GPU-seconds above at \$3.49 per H100-hour, the median on-demand H100 SXM price across 45 providers (checked 22 November 2026). API twins: the persona's input tokens counted with GPT-4.1's tokenizer (34,042 per person for the JSON persona of the GPT-4.1 twin, 26,808 for the text persona) at list input prices (GPT-4.1 \$2.00, GPT-4.1-mini \$0.40 and Gemini 2.5 Flash \$0.30 per million tokens; Gemini's own tokenizer will differ), one call per person and no output, so a lower bound. The Bayesian observer runs on a CPU in about a millisecond per person: about \$1 per million twins even at an H100's hourly price. The persona-summary, demographics-only and fine-tuned twins (60--72\%) are not priced because their prompts are not released. Batch pricing halves the API cost and the cheapest H100 roughly halves the GPU cost; at hyperscaler H100 prices (\$6.88--12.29) the Jev twin costs more than the GPT-4.1-mini lower bound but stays below the GPT-4.1 one.

\textbf{Bayesian observer.} A personal intercept, price sensitivity and three taste factors, updated by empirical Bayes from the same 20 choices. Its taste factors are estimated per product from other people's answers to the 40 products, so it cannot score a product nobody has answered, and it does not read the profile. The twin has no per-product estimates: it was trained to predict 32 of the products, and on the other 8 its unnormalized held-out accuracy is 76.8\% and $r$ 0.394 (on the 32: 76.5\%, 0.379).

\textbf{Market demand.} Over the 316 development people, the Jev twins' mean P(buy) at each of the ten displayed prices is on average 1.2 points from the share of people who would buy; the released GPT-4.1 twins' yes rate is 9.5 points off.

\textbf{Beyond purchases} (pilots, development people). The same recipe: the 4B model, one new shared adapter, a persona and 20 of the person's earlier answers. \emph{Across studies:} trained on half the people in 13 studies of the panel's mega-study and tested on 730 others (103 variables), $r$ across people averaged over studies is 0.224, against 0.149 and 0.152 for the released GPT-5 and Gemini 3 Pro twins \citep{peng2025funhouse} (+0.075 [0.045, 0.107], +0.072 [0.041, 0.106]; with our single answer, as they give, +0.042 [0.012, 0.072] and +0.039 [0.006, 0.074]); 0.170 for the GPT-4.1 twin; no detected difference from an ensemble of the released twins (+0.015 [$-$0.014, 0.045]). Here most of the signal comes from the persona: the person's own answers add +0.021 [$-$0.016, 0.060]. \emph{Held-out studies:} the adapter was trained on 14 other studies and tested on 4 left out of its training (518 people), $r$ is 0.21 [0.16, 0.25] without items that repeat the persona, and 0.03 with another person's persona; on the raw variables, 0.228 shows no detected difference from the best single released twin (0.206); the ensemble of nine released twins scores 0.266. None of the base model's documented training sources is Twin-2K-500 or its mega-study; two synthetic sets are not itemized.

\textbf{VRAM} (Fig.~\ref{fig:hw}). Peak GPU memory, summed over GPUs, for the most demanding person, 16-bit weights, no offloading: Jev twin 12.3\,GiB on one GPU, prompted Qwen2.5-32B 62.4\,GiB on two (62.0 on one H100), Qwentaur 4B 7.9\,GiB on one and Centaur 70B 132.6\,GiB on two. GPU sizes as sold (16\,GB is 14.9\,GiB).

% Standard float lets the appendix text continue without an early column break.
% Keep a final float-only column top-aligned instead of vertically centered.
\makeatletter
\setlength{\@fptop}{0pt}
\makeatother

\textbf{Jacobian lens} (Fig.~\ref{fig:lens}). $J_\ell$ is the mean Jacobian of the last layer's state with respect to layer $\ell$'s \citep{gurnee2026workspace}, fitted with Gurnee et al.'s code on 200 Wikipedia passages (they use 1,000) and read out, as the logit lens is, along the yes-minus-no direction of the output layer. On 30 further passages the lens's top token agrees with the model's next-token prediction more often than the logit lens's at every layer after the first (layer 25: 22\% vs 11\%; layer 31: 64\% vs 56\%). With this person its top token is ``No'' from layer 28 on; without, it returns to ``Yes'' at layers 29--30. Read-outs in the first third of the layers are noisy \citep{gurnee2026workspace}.

The bars show $\|h_\ell^{\rm full}-h_\ell^{\rm none}\|_2/\|h_\ell^{\rm none}\|_2$ at the decision position, averaged over this person's ten questions; the curves show the single question in Fig.~\ref{fig:simple}. The lens is an illustration of one person's question; it does not establish a general mechanism for preference inference.

\end{document}